\documentclass[lettersize,journal]{IEEEtran}
\usepackage{amsmath,amsfonts}
\usepackage{algorithmic}
\usepackage{algorithm}
\usepackage{array}
\usepackage[caption=false,font=normalsize,labelfont=sf,textfont=sf]{subfig}
\usepackage{textcomp}
\usepackage{stfloats}
\usepackage{url}
\usepackage{verbatim}
\usepackage{graphicx}
\usepackage{cite}
\begin{document}

\title{Towards Free-Breathing 3D Ultrasound Imaging: A Respiratory Motion-Aware Robotic Framework}

\author{Feng Li, \IEEEmembership{Graduate Student Member, IEEE}, Ziyuan Li, and Nassir Navab, \IEEEmembership{Fellow, IEEE}%
\thanks{Feng Li, Ziyuan Li, and Nassir Navab are with the Chair for Computer Aided Medical Procedures, Technical University of Munich, Munich, Germany.}%
\thanks{Feng Li and Nassir Navab are with the Munich Center for Machine Learning, Munich, Germany}%
\thanks{Feng Li and Ziyuan Li contributed equally to this work.}%
\thanks{Corresponding author: Feng Li
(e-mail: feng.li@tum.de)}.
}



\maketitle

\begin{abstract}
Robotic ultrasound (US) has shown considerable potential for clinical diagnosis and image-guided interventions. However, volumetric imaging of abdominal organs remains challenging due to tissue displacement and deformation induced by respiration and probe--tissue interaction. In this work, we present a respiratory motion-aware robotic US framework towards free-breathing three-dimensional (3D) imaging. Admittance-based control enables continuous compliant scanning, while force feedback serves as a respiratory surrogate for reference frame selection. Automatic anatomical segmentation supports hierarchical motion correction comprising dense in-plane deformation estimation, inter-segment alignment, and global contour refinement. The corrected US images and segmentation maps are compounded using a shared spatial mapping to generate 3D US volumes and anatomical surface representations. The framework is evaluated through in vivo gallbladder imaging in a healthy volunteer during spontaneous breathing of limited amplitude. Compared with pose-only compounding, the proposed framework improves the mean Dice score from 0.589 to 0.829 and reduces the mean average surface distance by 52.3\% across two acquisitions evaluated against a breath-hold reference. These results demonstrate the feasibility of integrating compliant robotic acquisition and anatomical motion compensation towards free-breathing 3D US imaging.
\end{abstract}


\section{Introduction}
\label{sec:introduction}
\IEEEPARstart{U}{ltrasound} (US) imaging is widely used in clinical practice due to its real-time imaging capability, non-ionizing nature, and cost-effectiveness. Beyond conventional two-dimensional (2D) imaging, three-dimensional (3D) US reconstruction provides volumetric anatomical information for spatial assessment, organ volume measurement~\cite{pauletzki1996evaluation}, and image-guided interventions~\cite{ingram2025three}. Robotic US systems further enable reproducible probe positioning and controlled scanning trajectories, facilitating systematic volumetric reconstruction from spatially tracked 2D US images~\cite{sahrmann2024system}. However, reliable 3D reconstruction remains challenging for moving abdominal organs, such as the gallbladder, whose position and geometry vary continuously during respiration.

Conventional robotic 3D US reconstruction relies on spatially calibrated probe poses to integrate sequentially acquired images into a common coordinate system~\cite{li2025robotic,hennersperger2016towards}. Although accurate robot localization enables consistent image placement, such reconstruction typically assumes that the underlying anatomy remains approximately stationary during acquisition~\cite{treece2003high}. This assumption is challenged by respiratory-induced tissue displacement and deformation, particularly in abdominal imaging~\cite{mezheritsky2022population}. Consequently, images acquired at different respiratory phases may represent inconsistent anatomical states, resulting in blurred boundaries and geometric distortions in the reconstructed volume~\cite{atkinson2001respiratory,kainz2015fast}. These effects become particularly relevant during continuous robotic scanning, where volumetric acquisition may span multiple respiratory cycles. Accurate probe localization alone is therefore insufficient to ensure anatomically consistent reconstruction under respiratory motion.

\begin{figure}[!t]
    \centering
    \includegraphics[width=\columnwidth]{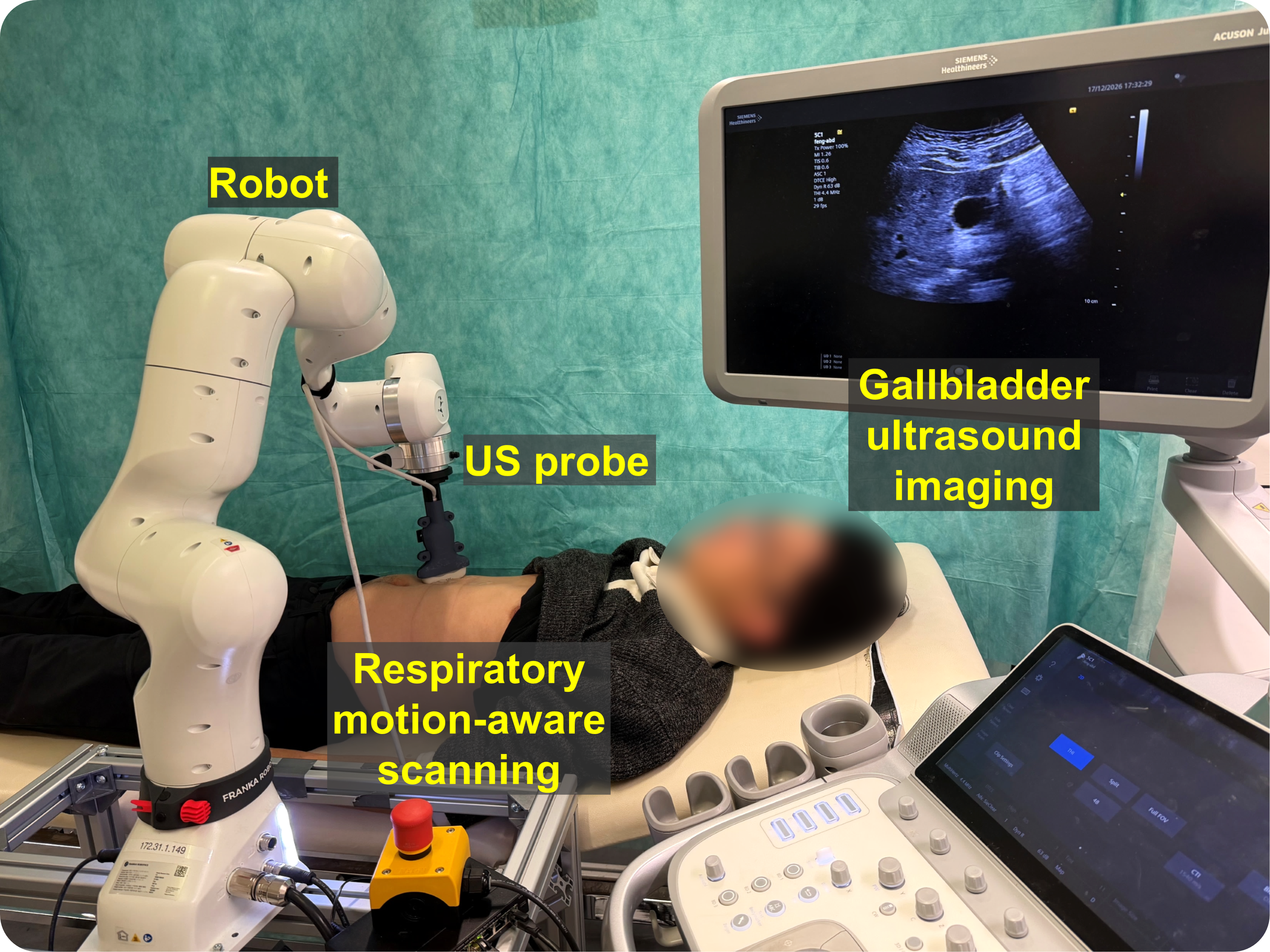}
    \caption{Respiratory motion-aware robotic ultrasound imaging of the gallbladder during spontaneous breathing using continuous compliant scanning.}
    \label{fig:teaser}
\end{figure}

Existing robotic US studies have investigated compliant force control~\cite{bao2021constant}, respiratory motion tracking, and motion-compensated reconstruction. Admittance-based control enables the probe to respond to respiratory-induced surface motion, while respiratory monitoring provides information for motion compensation~\cite{cao2025respiratory}. Velikova et al.~\cite{velikova2024implicit} employed implicit neural representations to mitigate breathing-induced artifacts in robotic 3D US reconstruction of the abdominal aorta. Image-based deformation estimation further offers the potential to compensate for nonrigid anatomical motion beyond that explained by probe displacement~\cite{li2024nonrigid}. Nevertheless, maintaining stable probe--tissue interaction does not necessarily ensure internal anatomical consistency, while local motion correction may leave residual inconsistencies across the entire sweep. These challenges motivate a unified framework that jointly addresses robotic acquisition and anatomical motion compensation at both local and global levels.

In this work, we present a respiratory motion-aware robotic US framework towards free-breathing 3D imaging, as illustrated in Fig.~\ref{fig:teaser}. An admittance-based controller facilitates compliant probe--tissue interaction during continuous scanning, while robot-estimated interaction forces are further exploited as a respiratory surrogate for reference frame selection. Building upon previous work on US-based tissue deformation estimation~\cite{li2026robotic}, we introduce a hierarchical motion compensation strategy integrating local deformation correction with global anatomical refinement. The resulting shared spatial mapping enables motion-compensated reconstruction of both US intensities and anatomical representations. We investigate the feasibility of the proposed framework through in vivo gallbladder imaging under spontaneous respiratory motion.

The main contributions of this work are summarized as follows:

\begin{itemize}
    \item A respiratory motion-aware robotic US framework integrating compliant scanning and force-guided respiratory reference selection for continuous volumetric acquisition under respiratory motion.
    \item A hierarchical motion compensation approach combining reference-guided dense deformation estimation, inter-segment alignment, and global anatomical consistency refinement for 3D US reconstruction.
    \item A preliminary in vivo feasibility study evaluating motion-compensated gallbladder reconstruction during spontaneous breathing against a breath-hold reference.
\end{itemize}

\section{Related Work}
\label{sec:related work}

\subsection{Compliant Robotic Ultrasound Acquisition}
Stable probe--tissue interaction is essential for robotic US imaging, particularly when scanning anatomies affected by physiological motion. Force control and compliant interaction strategies have been widely investigated to regulate probe contact and improve acquisition consistency \cite{jiang2023robotic,hogan1985impedance,keemink2018admittance}. Jiang et al.~\cite{jiang2020automatic} combined US confidence maps with robot-estimated contact forces to optimize probe orientation relative to the tissue surface. To accommodate respiratory motion, Nadeau et al.~\cite{nadeau2011automatic} proposed predictive image-based control for tracking moving anatomical structures, while Yuan and Lee~\cite{yuan2024robot} developed an adaptive force controller to compensate for respiratory disturbances. More recently, Cao et al.~\cite{cao2025respiratory} integrated vision-based respiratory motion monitoring with admittance control and subsequent 3D motion compensation. However, stable probe--tissue interaction does not necessarily ensure spatial consistency of the underlying anatomy during volumetric acquisition. In this work, we exploit robot-estimated interaction forces not only for compliant scanning but also as a respiratory surrogate to guide image-based deformation correction and anatomically consistent 3D reconstruction.

\subsection{Anatomical Localization and Segmentation}
\label{sec:related_segmentation}
Automatic anatomical localization and segmentation provide essential spatial and geometric information for ultrasound-based reconstruction. GBCNet~\cite{basu2022surpassing}, originally developed for gallbladder cancer classification, incorporates a Faster R-CNN detector to localize gallbladder regions in US images. The Segment Anything Model (SAM)~\cite{kirillov2023segment} enables flexible object segmentation using point, box, or mask prompts, while HQ-SAM~\cite{ke2023segment} improves boundary delineation by incorporating a high-quality output token and multi-level image features. Although these methods provide anatomical information from individual US images, maintaining segmentation consistency across consecutive frames remains challenging under respiratory motion. In this work, we combine detection-based initialization with prompt-based segmentation and deformation-guided temporal propagation to obtain consistent anatomical contours throughout the robotic sweep.

\subsection{Ultrasound Motion Estimation}
\label{sec:related_motion}
Dense image correspondence provides a means of estimating tissue displacement and deformation that cannot be directly inferred from robotic probe motion. In previous work, Li et al.~\cite{li2026robotic} introduced USCorUNet to estimate bidirectional in-plane deformation fields between US images for deformation-aware CBCT updating. The network combines a ResUNet-style architecture with local correlation features and is trained using optical-flow pseudo-labels from RAFT~\cite{teed2020raft}, together with photometric consistency and spatial regularization. While the original framework primarily addresses probe-induced and externally induced tissue deformation, physiological motion introduces additional challenges due to its temporal variability and nonrigid nature. Building upon this deformation estimation approach, we adapt USCorUNet to respiratory motion and integrate dense deformation estimation with force-guided reference selection for motion-compensated 3D US reconstruction.

\subsection{Motion-Aware 3D Ultrasound Reconstruction}
\label{sec:related_contours}
Spatially tracked US images enable volumetric reconstruction by integrating individual imaging planes. However, anatomical motion may introduce geometric inconsistencies between neighboring slices. Velikova et al.~\cite{velikova2024implicit} introduced implicit neural representations for breathing-compensated robotic US reconstruction of the abdominal aorta. Robotic US compounding has also been combined with kinematic anatomical modeling for spinal motion visualization~\cite{li2026ultrasound}. Anatomical shape priors provide additional means of improving spatial continuity. Barratt et al.~\cite{barratt2004reconstruction} employed weighted cubic smoothing splines to refine vessel contour alignment and surface reconstruction from freehand 3D US images. Building upon these concepts, our framework combines force-guided reference selection, explicit nonrigid deformation estimation, and global contour refinement. Rather than refining only the reconstructed surface, contour-guided corrections are incorporated into a shared spatial mapping for both US intensity and segmentation probability fusion.

\section{Methods}
\label{sec:methods}

\begin{figure*}[tp]
    \centering
    \includegraphics[width=0.85\textwidth]{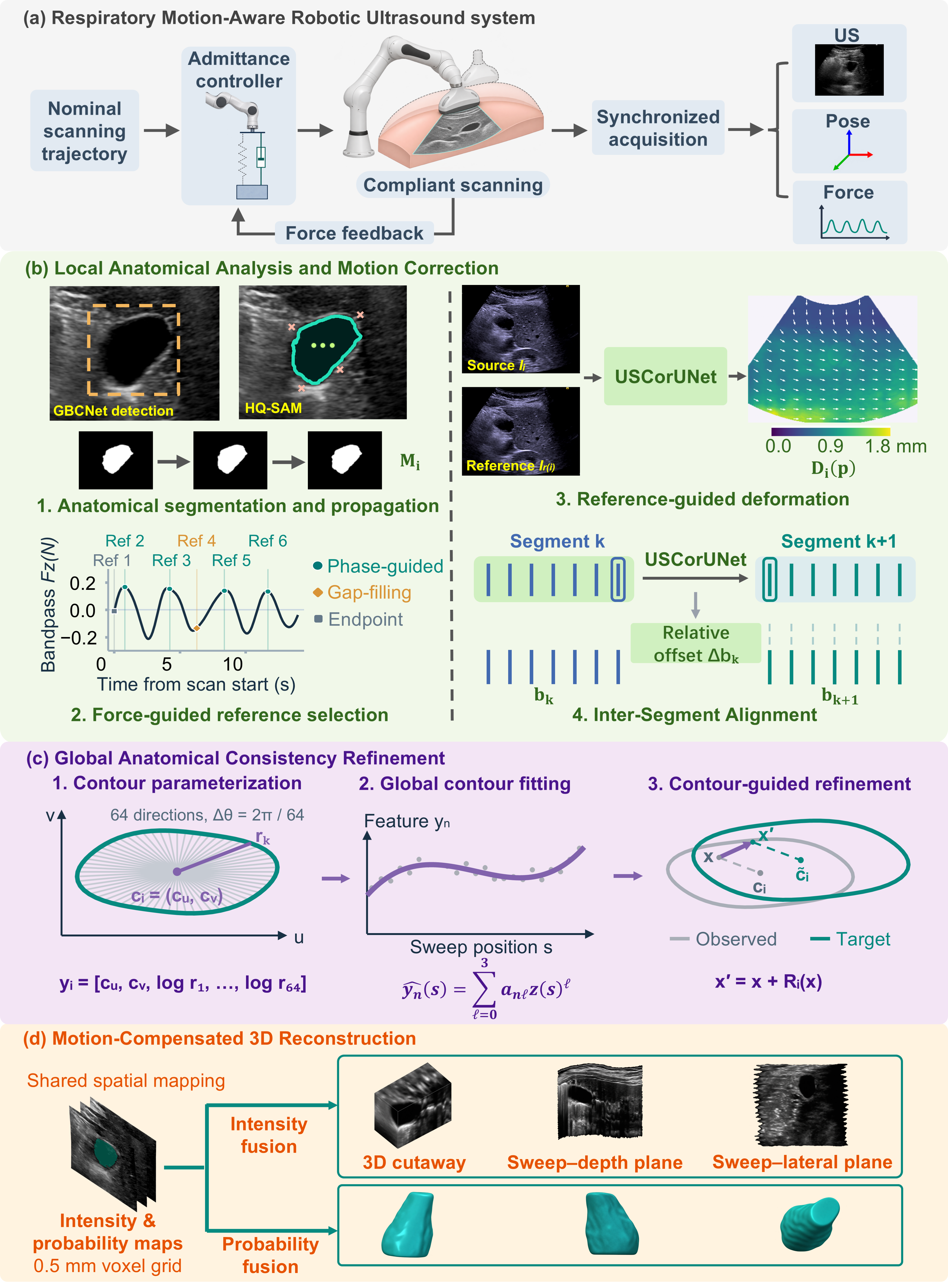}
    \caption{Overview of the proposed respiratory motion-aware robotic US framework. (a) Compliant robotic scanning and synchronized acquisition. (b) Anatomical segmentation, force-guided reference selection, dense deformation correction, and inter-segment alignment. (c) Global contour modeling and anatomical refinement. (d) Motion-compensated 3D reconstruction through shared-map fusion.}
    \label{fig:method_overview}
\end{figure*}

As illustrated in Fig.~\ref{fig:method_overview}, the framework integrates four modules: compliant robotic acquisition, local anatomical analysis and motion correction, global anatomical consistency refinement, and motion-compensated 3D reconstruction. Synchronized US images, robot poses, and interaction forces provide spatial and respiratory information for local-to-global motion compensation, enabling volumetric fusion of US intensities and anatomical probabilities within a shared coordinate system.

\subsection{Respiratory Motion-Aware Robotic Ultrasound System}
\label{sec:robotic_acquisition}

\subsubsection{Compliant Robotic Scanning}
To accommodate respiratory-induced surface motion, we develop a hybrid admittance--impedance controller for the 7-DoF Franka Research 3 (FR3), combining normal force admittance with Cartesian proportional--derivative (PD) control~\cite{hogan1985impedance,keemink2018admittance}. The normal interaction force is obtained by projecting the robot-estimated external force onto the predefined contact direction:

\begin{equation}
    F_n=\mathbf{n}^{\mathrm{T}}
    (\hat{\mathbf{f}}_{\mathrm{ext}}-\mathbf{f}_b),
    \label{eq:normal_force}
\end{equation}

where $\hat{\mathbf{f}}_{\mathrm{ext}}$ is the estimated external force, $\mathbf{f}_b$ is the force bias, and $\mathbf{n}=[0,0,-1]^{\mathrm{T}}$ defines the contact direction in the robot base frame. Following first-order low-pass filtering, the normal displacement $\xi$ is governed by a virtual mass--damper model:

\begin{equation}
    M_a\ddot{\xi}+B_a\dot{\xi}
    =\mathcal{S}(F_d-\bar{F}_n),
    \label{eq:admittance}
\end{equation}

where $M_a$ and $B_a$ denote the virtual mass and damping, $F_d$ is the desired contact force, $\bar{F}_n$ is the filtered force, and $\mathcal{S}(\cdot)$ applies a deadband and saturation. The force-induced displacement and velocity are superimposed onto the nominal trajectory to obtain the compensated Cartesian reference:

\begin{equation}
\begin{aligned}
    \mathbf{p}_d &= \mathbf{p}_r+\xi\mathbf{n},\\
    \boldsymbol{\nu}_d &=
    [(\mathbf{v}_r+\dot{\xi}\mathbf{n})^{\mathrm{T}},
    \boldsymbol{\omega}_r^{\mathrm{T}}]^{\mathrm{T}},
\end{aligned}
\label{eq:compensated_reference}
\end{equation}

where $\mathbf{p}_r$, $\mathbf{v}_r$, and $\boldsymbol{\omega}_r$ denote the nominal position and linear and angular velocities. The compensated reference is tracked using Cartesian PD-based impedance control:

\begin{equation}
\begin{aligned}
    \boldsymbol{\tau}_{\mathrm{req}}
    &=\mathbf{J}^{\mathrm{T}}
    [\mathbf{K}_P\bar{\mathbf{e}}_x+
    \mathbf{K}_D(\boldsymbol{\nu}_d-\mathbf{J}\dot{\mathbf{q}})]\\
    &\quad+\boldsymbol{\tau}_{\mathrm{ns}}
    +\mathbf{c}(\mathbf{q},\dot{\mathbf{q}}),
\end{aligned}
\label{eq:cartesian_pd}
\end{equation}

where $\mathbf{J}$ is the end-effector Jacobian, $\mathbf{q}$ and $\dot{\mathbf{q}}$ are joint positions and velocities, $\bar{\mathbf{e}}_x$ is the bounded Cartesian pose error, and $\mathbf{K}_P$ and $\mathbf{K}_D$ are diagonal stiffness and damping matrices. The rotational error is computed on $\mathrm{SO}(3)$, while $\boldsymbol{\tau}_{\mathrm{ns}}$ and $\mathbf{c}$ represent null-space regulation~\cite{nakamura1986inverse} and Coriolis compensation, respectively. The controller is implemented in ROS~2 with a maximum integration step of $1~\mathrm{ms}$, incorporating force ramping, bounded admittance motion, and joint torque and torque-rate limits. A nominal scanning velocity of $2~\mathrm{mm/s}$ facilitates local anatomical correspondence while maintaining continuous acquisition. Controller parameters are summarized in Table~\ref{tab:controller_parameters}.

\subsubsection{Synchronized Acquisition and Spatial Representation}
\label{sec:preparation}
\begin{figure}[t]
    \centering
    \includegraphics[width=0.78\columnwidth]{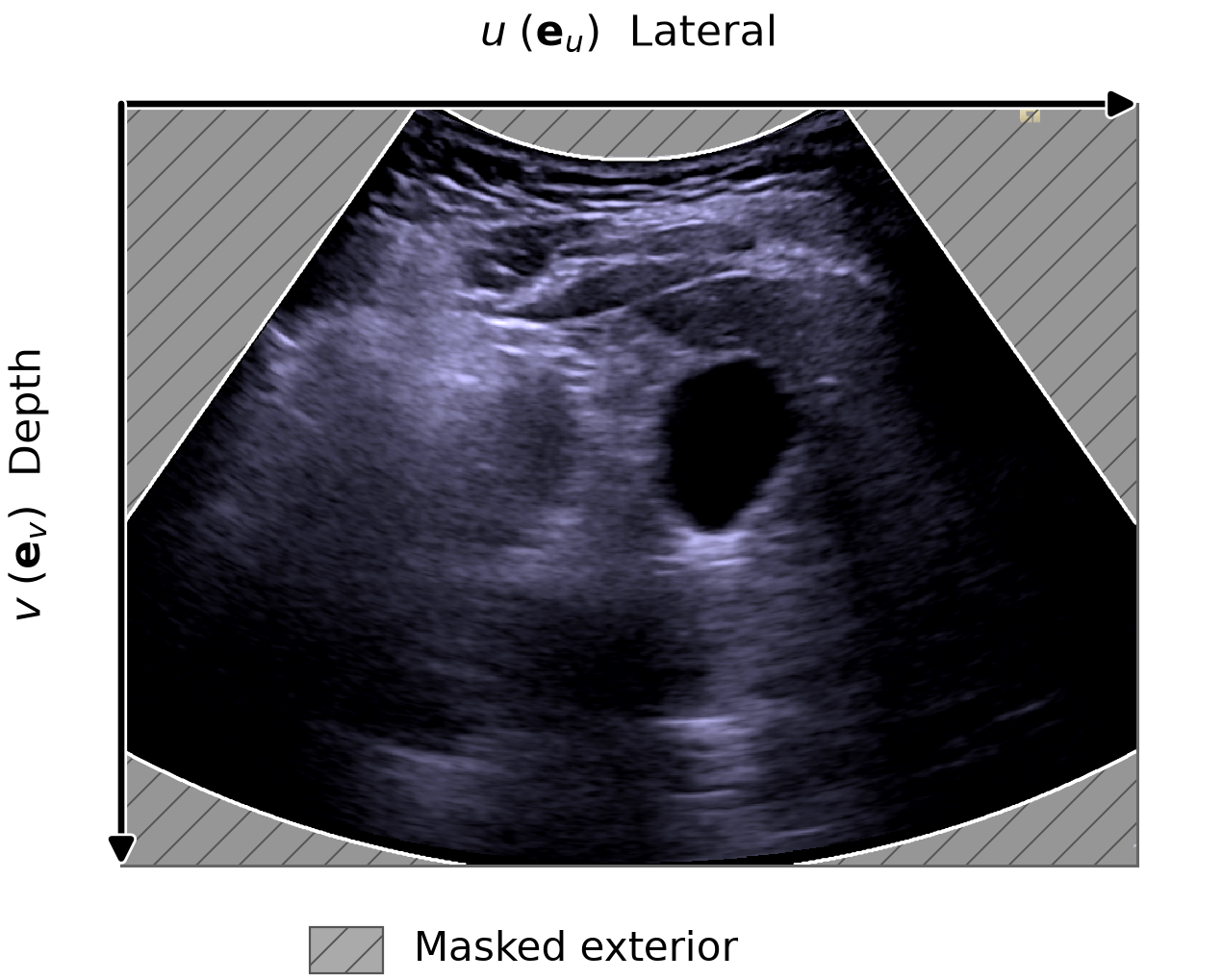}
    \caption{Local scan coordinate system and valid US imaging region.}
    \label{fig:image_coordinates}
\end{figure}

Time-stamped B-mode images $I_i$, robot poses, and estimated external forces are synchronously recorded. The fixed probe attachment maintains a constant transformation between the US imaging plane and the robot end-effector. As illustrated in Fig.~\ref{fig:image_coordinates}, a local scan coordinate system $(u,v,s)$ is established along the lateral, depth, and sweep directions, respectively. The sweep direction is approximately perpendicular to the US imaging plane. Given the approximately fixed probe orientation during scanning, the measured end-effector translation relative to the first frame is expressed in the local scan coordinates as $\boldsymbol{\tau}_i=\mathbf{Q}^{\mathrm{T}}(\mathbf{t}_i-\mathbf{t}_1)$, where $\mathbf{t}_i$ denotes the end-effector position in the robot base frame and $\mathbf{Q}=[\mathbf{e}_u,\mathbf{e}_v,\mathbf{e}_s]$ contains the three orthonormal local axes expressed in the robot base frame. The initial 3D position of pixel $\mathbf{p}=(p_u,p_v)^{\mathrm{T}}$ is then given by

\begin{equation}
    \mathbf{X}_i^0(\mathbf{p})=
    \begin{bmatrix}
        \tau_{i,u}+\delta_u p_u\\
        \tau_{i,v}+\delta_v p_v\\
        s_i
    \end{bmatrix},
    \label{eq:initial_geometry}
\end{equation}

where $\delta_u$ and $\delta_v$ denote the pixel spacings and $s_i=\tau_{i,s}$ represents the sweep position. This relative, translation-based representation provides the initial spatial mapping for volumetric reconstruction without requiring frame-wise orientation compensation. A sector mask excludes pixels outside the valid US imaging region.

\subsection{Local Anatomical Analysis and Motion Correction}
\label{sec:frame_analysis}
Given the synchronized US sequence, anatomical segmentation and force-guided reference selection provide the basis for local deformation correction and inter-segment alignment.

\subsubsection{Anatomical Segmentation and Propagation}
\label{sec:segmentation}
\label{sec:mask_propagation}
The gallbladder is localized using the Faster R-CNN detector released with GBCNet~\cite{basu2022surpassing}. Detections with confidence $\geq 0.25$ and dark connected regions of at least 12 pixels are retained and temporally associated using a bounding-box IoU threshold of $0.15$ and a maximum time gap of $0.6~\mathrm{s}$. Initialization candidates require confidence $\geq 0.85$ and at least eight detections within a $\pm0.8~\mathrm{mm}$ sweep-position neighborhood, with median confidence $\geq 0.85$. Given at least three candidates, frames at the temporal 25th, 50th, and 75th percentiles are selected, with duplicates removed.

Bounding boxes derived from detected dark regions, three positive points near the box center, and negative points outside the target region are used to initialize HQ-SAM~\cite{ke2023segment}. Following SAM~\cite{kirillov2023segment}, mask stability is evaluated as the IoU between binary masks generated using logit thresholds of $+1$ and $-1$. Predictions with stability scores of at least $0.80$ are retained.

Segmentation is propagated bidirectionally from the middle initialization frame with an accepted mask using adjacent-frame correspondences estimated by USCorUNet~\cite{li2026robotic}. The transported probability map provides positive and negative prompts and a bounding box expanded by $2.5~\mathrm{mm}$ per side for HQ-SAM refinement. Predictions failing the stability criterion or exceeding $1.5$ times the transported-mask area are discarded without updating the propagation state. Propagation terminates when the gap since the last accepted mask exceeds $0.5~\mathrm{s}$. For accepted frames, the sigmoid-transformed HQ-SAM probability map and binary foreground mask $M_i$ are retained for volumetric fusion and contour refinement, respectively.

\subsubsection{Force-Guided Respiratory Reference Selection}
\label{sec:references}
\begin{figure*}[t]
    \centering
    \includegraphics[width=0.95\textwidth]{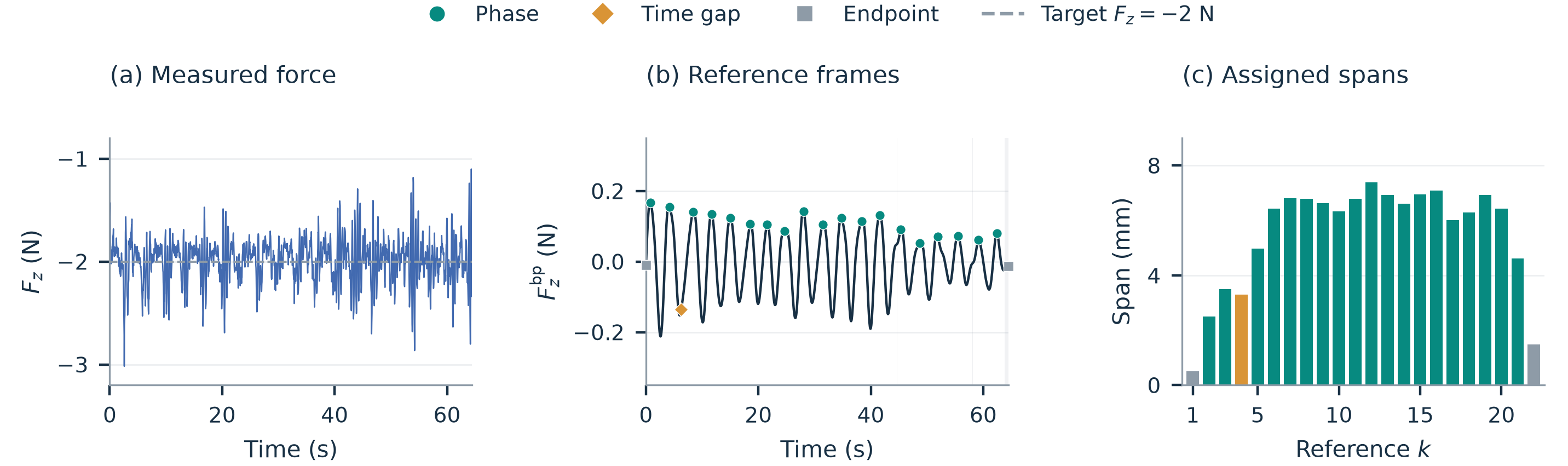}
    \caption{Force-guided respiratory reference selection. (a) Robot-estimated external force. (b) Filtered force signal and selected references. (c) Spatial extent of the resulting reference segments.}
    \label{fig:reference_selection}
\end{figure*}

Beyond contact force regulation, the robot-estimated external force provides a respiratory surrogate for reference selection. As illustrated in Fig.~\ref{fig:reference_selection}, the external force component $F_z(t)$ is resampled and bandpass-filtered within $0.1$--$0.6~\mathrm{Hz}$. Its instantaneous phase is estimated using the Hilbert transform. Phase-guided references are selected near reliable positive-going phase-zero crossings, with a minimum temporal separation of $1.5~\mathrm{s}$. Endpoint references and midpoint references for gaps exceeding $4~\mathrm{s}$ are retained to ensure spatial coverage.

Let $r_k$ denote the $k$th ordered reference frame. Each source frame $i$ is assigned to its nearest bracketing reference in sweep position, with ties assigned to the earlier reference, resulting in segments with boundaries halfway between neighboring references. We denote the assigned segment and reference by $k(i)$ and $r(i)=r_{k(i)}$, respectively. Phase-guided references provide approximately consistent respiratory-related anatomical states, while endpoint and gap-filling references maintain local correspondence throughout the sweep.

\subsubsection{Reference-Guided Dense Motion Correction}
\label{sec:motion_correction}
\label{sec:dense}
Building upon the deformation estimation approach introduced by Li et al.~\cite{li2026robotic}, USCorUNet estimates dense in-plane correspondence between source frame $I_i$ and its assigned reference $I_{r(i)}$. Direct reference-based registration establishes a common local anatomical state within each segment. Let $\mathbf{f}_{ir(i)}(\mathbf{p})$ denote the predicted displacement from source pixel $\mathbf{p}$ to its corresponding reference location. The in-plane correction accounts for both the image-derived displacement and the relative probe translation:

\begin{equation}
\begin{aligned}
    \mathbf{D}_i(\mathbf{p})
    &=
    \begin{bmatrix}
        \delta_u f^u_{ir(i)}(\mathbf{p})\\
        \delta_v f^v_{ir(i)}(\mathbf{p})
    \end{bmatrix}
    +\boldsymbol{\tau}_{r(i),uv}
    -\boldsymbol{\tau}_{i,uv},
\end{aligned}
\label{eq:dense_correction}
\end{equation}

where $f^u$ and $f^v$ denote lateral and depth displacements, respectively. This compensates for estimated in-plane anatomical motion without altering $s_i$.

\subsubsection{Inter-Segment Alignment}
\label{sec:boundary}
Since neighboring segments are aligned to different references, residual offsets may remain at their boundaries. For each adjacent segment pair $k$ and $k+1$, we select the nearest boundary frames $i$ and $j$ in sweep position and estimate their correspondence using USCorUNet. For $\mathbf{p}'=\mathbf{p}+\mathbf{f}_{ij}(\mathbf{p})$, the residual mismatch after dense motion correction is

\begin{equation}
\begin{aligned}
    \mathbf{r}_{ij}(\mathbf{p})
    &=[\mathbf{X}_{j,uv}^{0}(\mathbf{p}')
    +\mathbf{D}_j(\mathbf{p}')]\\
    &\quad-[\mathbf{X}_{i,uv}^{0}(\mathbf{p})
    +\mathbf{D}_i(\mathbf{p})].
\end{aligned}
\label{eq:boundary_observation}
\end{equation}

The relative offset $\Delta\mathbf{b}_k$ is estimated using the component-wise median of available correspondences, and segment offsets are progressively accumulated:

\begin{equation}
    \Delta\mathbf{b}_k=
    -\operatorname*{median}_{\mathbf{p}}\mathbf{r}_{ij}(\mathbf{p}),
    \qquad
    \mathbf{b}_{k+1}=\mathbf{b}_k+\Delta\mathbf{b}_k.
    \label{eq:median_offsets}
\end{equation}

For each connected sequence of valid boundaries, accumulation starts at zero, and mean-offset subtraction removes common translation. The motion-corrected coordinates combine dense deformation and segment-level alignment:

\begin{equation}
    \mathbf{X}_i^1(\mathbf{p})=
    \begin{bmatrix}
        \mathbf{X}_{i,uv}^{0}(\mathbf{p})
        +\mathbf{D}_i(\mathbf{p})
        +\mathbf{b}_{k(i)}\\
        s_i
    \end{bmatrix}.
    \label{eq:db_map}
\end{equation}

\subsection{Global Anatomical Consistency Refinement}
\label{sec:contours}
Despite local motion correction, residual anatomical inconsistencies may remain across the sweep. We therefore model global contour evolution to refine the spatial mapping of the observed gallbladder region.

\subsubsection{Global Contour Modeling}
The accepted gallbladder contours are transformed using \eqref{eq:db_map}. Each contour is parameterized by its area centroid $\mathbf{c}_i=(c_{iu},c_{iv})^{\mathrm{T}}$ and 64 radial distances sampled at $\theta_m=2\pi m/64$, $m=0,\ldots,63$, forming a 66-dimensional descriptor:

\begin{equation}
    \mathbf{y}_i=
    [c_{iu},c_{iv},\log r_{i0},\ldots,\log r_{i63}]^{\mathrm{T}}.
    \label{eq:features}
\end{equation}

Here, $r_{im}$ is the radial distance from the centroid to the outermost positive contour intersection. Contours with exterior centroids or incomplete radial support are excluded. Each descriptor component is fitted independently along the normalized sweep position using a cubic polynomial:

\begin{equation}
\begin{aligned}
    \widehat{y}_n(s)&=\sum_{\ell=0}^{3}a_{n\ell}z(s)^\ell,\\
    z(s)&=2\frac{s-s_{\min}}{s_{\max}-s_{\min}}-1,
\end{aligned}
\label{eq:spatial_cubic}
\end{equation}

where $n=1,\ldots,66$ and $s_{\min}$ and $s_{\max}$ delimit the retained contour interval. The coefficients are estimated by weighted least squares, accounting for mask stability and radial reliability, with weights normalized within spatial bins.

To reduce residual inconsistencies while preserving local anatomical variations, partial contour refinement is applied with a correction strength of $\alpha=0.8$:

\begin{equation}
\begin{aligned}
    \widetilde{\mathbf{c}}_i
    &=\mathbf{c}_i+
    \alpha[\widehat{\mathbf{c}}(s_i)-\mathbf{c}_i],\\
    \widetilde{r}_{im}
    &=\exp(\log r_{im}+\alpha\Delta_{im}),
\end{aligned}
\label{eq:target_centroid}
\end{equation}

where $\widehat{\mathbf{c}}(s_i)$ is the fitted centroid and $\Delta_{im}$ is the difference between fitted and observed log-radii.

\subsubsection{Contour-Guided Spatial Refinement}
The refined contour defines a residual in-plane displacement that combines centroid translation and direction-dependent radial scaling. For $\mathbf{x}=\mathbf{X}_{i,uv}^{1}(\mathbf{p})$, the displacement is expressed as

\begin{equation}
\begin{aligned}
    \mathbf{R}_i(\mathbf{x})
    &=\widetilde{\mathbf{c}}_i-\mathbf{c}_i\\
    &\quad+
    \left(\frac{\widetilde{r}_i(\theta)}{r_i(\theta)}-1\right)
    (\mathbf{x}-\mathbf{c}_i),
\end{aligned}
\label{eq:local_residual}
\end{equation}

where $\theta$ is the direction of $\mathbf{x}-\mathbf{c}_i$, and the observed and refined radii are obtained through periodic angular interpolation. For frames without eligible contours within the accepted contour interval, contour features are interpolated along the sweep.


The final spatial mapping is given by

\begin{equation}
    \mathbf{X}_i^{\mathrm{final}}(\mathbf{p})
    =
    \begin{bmatrix}
        \mathbf{x}+\mathbf{R}_i(\mathbf{x})\\
        s_i
    \end{bmatrix},
    \label{eq:final_map}
\end{equation}

integrating dense deformation, inter-segment alignment, and global contour refinement within a shared local-to-global spatial representation.

\subsection{Motion-Compensated 3D Reconstruction}
\label{sec:fusion}
Using the corrected mapping in \eqref{eq:final_map}, US intensities and anatomical probabilities are compounded into a common isotropic voxel grid with a spacing of $0.5~\mathrm{mm}$. For grayscale reconstruction, the frame closest to the center of each occupied $0.5~\mathrm{mm}$ sweep interval is retained, together with the first and last frames of each reference segment, yielding the grayscale frame set $\mathcal{G}$. All accepted segmentation frames constitute the anatomical frame set $\mathcal{M}$.

Each valid pixel contributes to its eight neighboring voxels through trilinear weighting. Let $C_i(\mathbf{p})$ denote the US intensity or foreground probability at pixel $\mathbf{p}$, and let $\beta_i(\mathbf{p},\mathbf{v})$ denote its contribution to voxel $\mathbf{v}$ according to the corrected coordinates. Both reconstruction volumes are obtained using the shared fusion rule:

\begin{equation}
    V_{\mathcal{F}}(\mathbf{v})=
    \frac{
        \sum_{i\in\mathcal{F}}\sum_{\mathbf{p}}
        \beta_i(\mathbf{p},\mathbf{v})C_i(\mathbf{p})
    }{
        \sum_{i\in\mathcal{F}}\sum_{\mathbf{p}}
        \beta_i(\mathbf{p},\mathbf{v})
    },
    \label{eq:shared_fusion}
\end{equation}

where $\mathcal{F}=\mathcal{G}$ yields the grayscale volume and $\mathcal{F}=\mathcal{M}$ yields the anatomical probability volume. Gaussian smoothing with $\sigma=0.5~\mathrm{mm}$ is applied along the grayscale sweep direction. The probability volume is thresholded to obtain a binary anatomical label, from which a triangular surface of the retained gallbladder component is extracted and smoothed for visualization. Both volumes are defined within their respective acquired support, preserving spatial correspondence between the reconstructed US intensities and observed anatomy.

\section{Experiments}
\label{sec:experiments}

\subsection{Experimental Setup}
\label{sec:experimental_setup}

\subsubsection{Robotic Ultrasound Platform}
The experimental platform consists of a seven-DoF Franka Research 3 (FR3, Franka Emika GmbH, Munich, Germany) robotic manipulator and a clinical ultrasound system (ACUSON Juniper, Siemens Healthineers AG, Erlangen, Germany). The robot manipulates the US probe along a predefined scanning trajectory using the proposed hybrid admittance--impedance controller implemented in ROS~2. The nominal scanning velocity and target contact force are set to $2\,\mathrm{mm/s}$ and $2\,\mathrm{N}$, respectively. The principal controller parameters are summarized in Table~\ref{tab:controller_parameters}.

\begin{table}[t]
    \caption{Parameters of the robotic scanning controller.}
    \label{tab:controller_parameters}
    \centering
    \footnotesize
    \setlength{\tabcolsep}{5pt}
    \begin{tabular}{lc}
        \hline
        Parameter & Value \\
        \hline
        Nominal scanning velocity & 2 mm/s \\
        Target contact force & 2 N \\
        Force ramp rate & 2 N/s \\
        Force filter time constant & 0.02 s \\
        Force deadband & 0.05 N \\
        Virtual mass $M_a$ & 1.5 kg \\
        Virtual damping $B_a$ & 35 N$\cdot$s/m \\
        Translational stiffness & 900 N/m \\
        Translational damping & 60 N$\cdot$s/m \\
        Rotational stiffness & 20 N$\cdot$m/rad \\
        Rotational damping & 8.94 N$\cdot$m$\cdot$s/rad \\
        \hline
    \end{tabular}
\end{table}

\subsubsection{Data Acquisition and Implementation}
B-mode images, robot poses, and robot-estimated external wrenches are synchronously recorded. The acquired US images have a resolution of $880\times660$ pixels with a nominal pixel spacing of $0.1661\,\mathrm{mm}$ and are temporally matched to robot measurements within $5\,\mathrm{ms}$. The probe orientation remains approximately fixed, with the US imaging plane approximately perpendicular to the sweep direction. Both US intensity and anatomical probability volumes are reconstructed on a $0.5\,\mathrm{mm}$ isotropic voxel grid.

\subsubsection{Network Adaptation}
\label{sec:network_adaptation}
We fine-tune the released USCorUNet Base checkpoint~\cite{li2026robotic} for respiratory motion using nine free-breathing liver US sequences from CLUST~\cite{petrusca2013hybrid,de2013learning}. Subjects are split into training ($n=6$), validation ($n=1$), and test ($n=2$) sets before pair generation. RAFT~\cite{teed2020raft} provides bidirectional pseudo-labels for adjacent frames and pairs separated by $0.5$, $1$, $2$, $3$, and $5\,\mathrm{s}$. Training combines teacher supervision, photometric consistency, smoothness, and folding penalties~\cite{li2026robotic} with an additional cycle-consistency loss. We use AdamW (initial learning rate $10^{-5}$, weight decay $10^{-4}$, effective batch size four) and select the best validation checkpoint for reconstruction.

\subsection{Respiratory Acquisition Protocol}
\label{sec:respiratory_acquisition}
To investigate the feasibility of the proposed framework under physiological respiratory motion, three gallbladder sweeps were acquired from a healthy volunteer, including two free-breathing acquisitions (N1 and N2) and one breath-hold acquisition (H). Each sweep was reconstructed independently using its corresponding US images, robot poses, and force measurements. The breath-hold acquisition serves as a reference with reduced respiratory motion for evaluating cross-scan anatomical consistency. The study was approved by the institutional ethics committee, and written informed consent was obtained from the participant.


\subsection{Evaluation of Contact Force Regulation}
\label{sec:robotic_evaluation}
The contact force regulation capability of the proposed controller is evaluated through a static contact experiment using an external force sensor. During in vivo acquisition, robot-estimated interaction forces are utilized for respiratory reference selection, while the contribution of force guidance to reconstruction is evaluated through ablation experiments.

\subsection{Evaluation of Motion-Compensated Reconstruction}
\label{sec:cross_scan_design}
All acquisitions were performed within the same robot coordinate system without repositioning the participant. The recorded robot poses provide an initial spatial correspondence between independently reconstructed volumes. Each free-breathing reconstruction is spatially aligned with the breath-hold reference and evaluated within their common acquired support, defined as the intersection of their valid reconstructed regions. Grayscale agreement is quantified using mean absolute error (MAE), root mean square error (RMSE), relative MAE (RMAE), and normalized cross-correlation (NCC). Anatomical consistency is assessed using the Dice similarity coefficient, average surface distance (ASD), and signed label volume difference. The breath-hold reconstruction is treated as a comparison reference rather than independent anatomical ground truth.

\subsection{Ablation Study}
\label{sec:ablation_study}
To investigate the contribution of individual framework components, we evaluate the full method, a pose-only baseline, and six ablation configurations, as summarized in Table~\ref{tab:ablation_design}. All configurations share the segmentation masks obtained with the full method, while the affected spatial correction and reconstruction stages are recomputed. For the configuration without force guidance, the sweep is uniformly divided into the same number of segments as determined by the full method, with the frame closest to the spatial center of each segment selected as its reference. This ensures an equal number of reference frames while removing respiratory phase information from reference selection. All resulting volumes are evaluated against the same breath-hold reference reconstructed using the full framework.

\begin{table}[t]
    \caption{Ablation configurations.}
    \label{tab:ablation_design}
    \centering
    \footnotesize
    \setlength{\tabcolsep}{1pt}
    \renewcommand{\arraystretch}{1.15}
    \begin{tabular}{p{0.35\columnwidth}p{0.6\columnwidth}}
        \hline
        Configuration & Description \\
        \hline
        Full & All correction stages. \\
        Pose only & Recorded translations without $\mathbf{D}_i$, $\mathbf{b}_k$, or $\mathbf{R}_i$. \\
        w/o Dense Correction & Remove $\mathbf{D}_i$ and dependent $\mathbf{b}_k$. \\
        w/o Segment Alignment & Remove $\mathbf{b}_k$. \\
        w/o Contour Refinement & Remove $\mathbf{R}_i$. \\
        w/o Force Guidance & Uniform spatial references with matched count. \\
        Translation-only & Replace $\mathbf{D}_i$ by its median translation. \\
        Base Checkpoint & Use USCorUNet Base for motion correction. \\
        \hline
    \end{tabular}
\end{table}

\section{Results}
\label{sec:results}

\subsection{Contact Force Regulation}
\label{sec:results_force}
\begin{figure}[t]
    \centering
    \includegraphics[width=0.9\columnwidth]{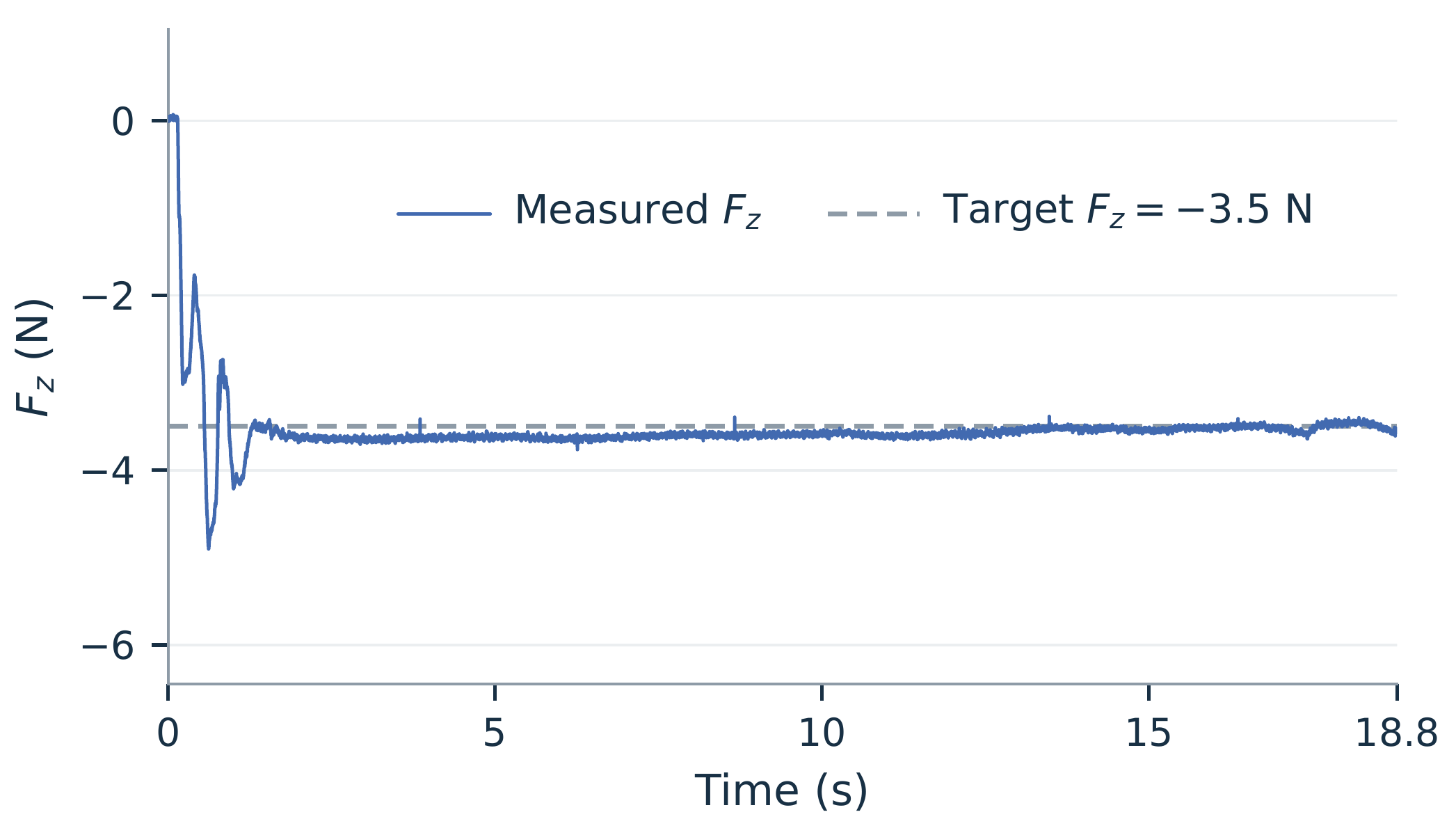}
    \caption{Experimental evaluation of contact force regulation on a static surface using an external force sensor.}
    \label{fig:results_force}
\end{figure}

To evaluate the proposed controller's ability to regulate
contact force, we conducted a static contact experiment using
an external force sensor. As shown in Fig.~\ref{fig:results_force},
the admittance-based controller maintained a relatively stable
contact force near the $3.5\,\mathrm{N}$ target after an initial
peak of $4.90\,\mathrm{N}$. From 1.9 to 18.8~s, the measured
force averaged $3.58 \pm 0.05\,\mathrm{N}$ (mean~$\pm$~SD),
with an RMSE of $0.096\,\mathrm{N}$ relative to the target.
These results provide preliminary evidence of the controller's
force regulation capability for compliant US acquisition.

During in vivo scanning, the target force was $2\,\mathrm{N}$,
and robot-estimated interaction forces were used for respiratory
reference selection, as illustrated in Fig.~\ref{fig:reference_selection}.
Because independent force measurements were unavailable during
respiration, dynamic force tracking accuracy was not quantitatively
assessed.

\subsection{Motion-Compensated 3D Reconstruction}
\label{sec:results_joint}
Two normal-breathing acquisitions, N1 and N2, and one breath-hold acquisition, H, were independently reconstructed using the proposed framework. Table~\ref{tab:native_results} summarizes the acquired data and reconstruction outputs. The reconstructed label volumes represent the observed portions of the gallbladder rather than complete-organ volumes.

\begin{table}[t]
    \caption{Independent reconstruction outputs.}
    \label{tab:native_results}
    \centering
    \footnotesize
    \setlength{\tabcolsep}{5pt}
    \begin{tabular}{lrrrr}
        \hline
        Scan & Frames & Gray sources & Masks & Label (mL) \\
        \hline
        N1 & 1678 & 244 & 481 & 10.537 \\
        N2 & 1128 & 177 & 403 & 8.689 \\
        H  & 1400 & 211 & 697 & 13.793 \\
        \hline
    \end{tabular}
\end{table}

\begin{figure*}[tp]
    \centering
    \includegraphics[width=0.77\textwidth]{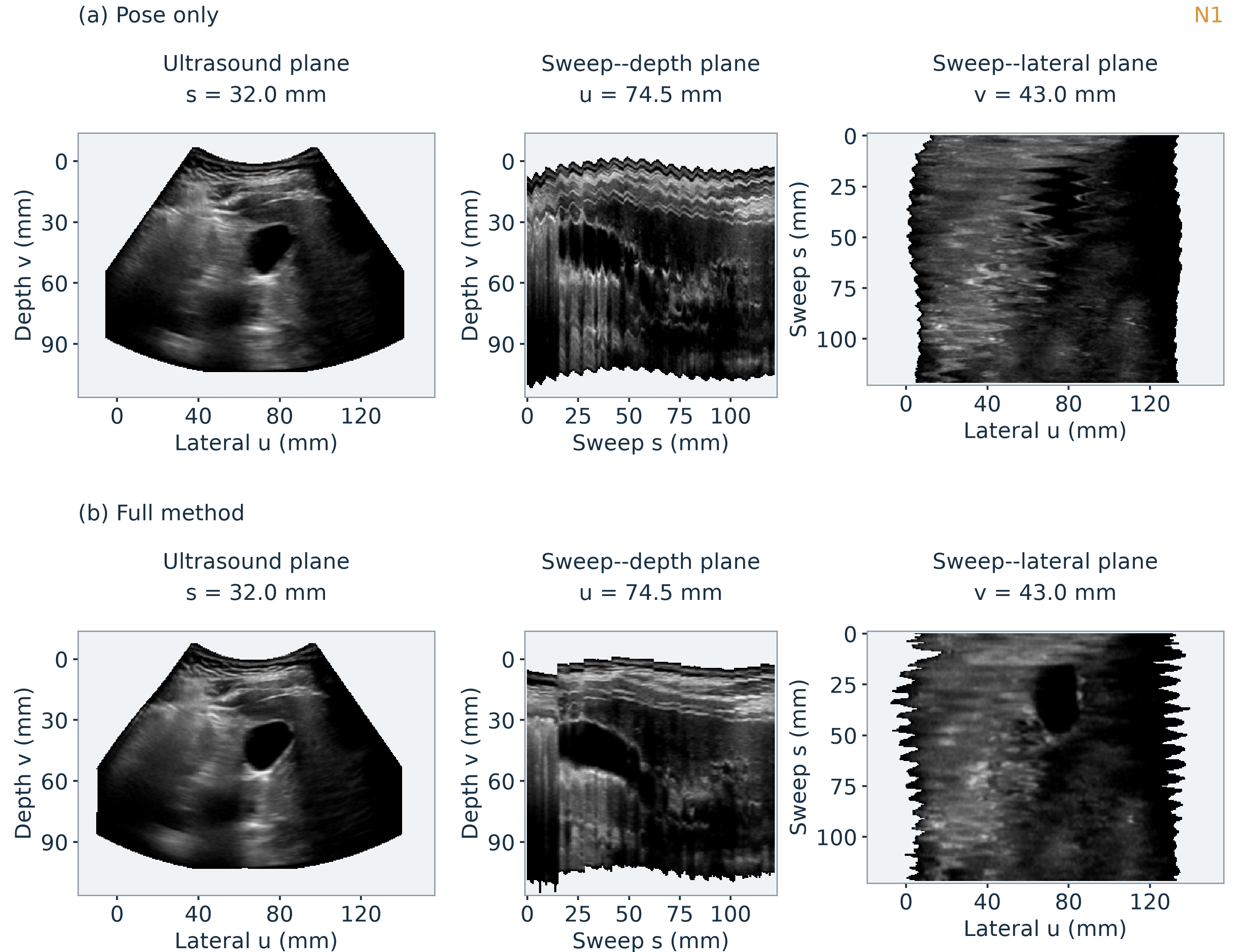}
    \caption{3D US reconstruction of N1 using (a) pose-only compounding and (b) the full framework, visualized in the US, sweep--depth, and sweep--lateral planes. Identical section positions, physical scales, and intensity windows are used.}
    \label{fig:results_independent}
\end{figure*}

\begin{figure*}[tp]
    \centering
    \includegraphics[width=0.77\textwidth]{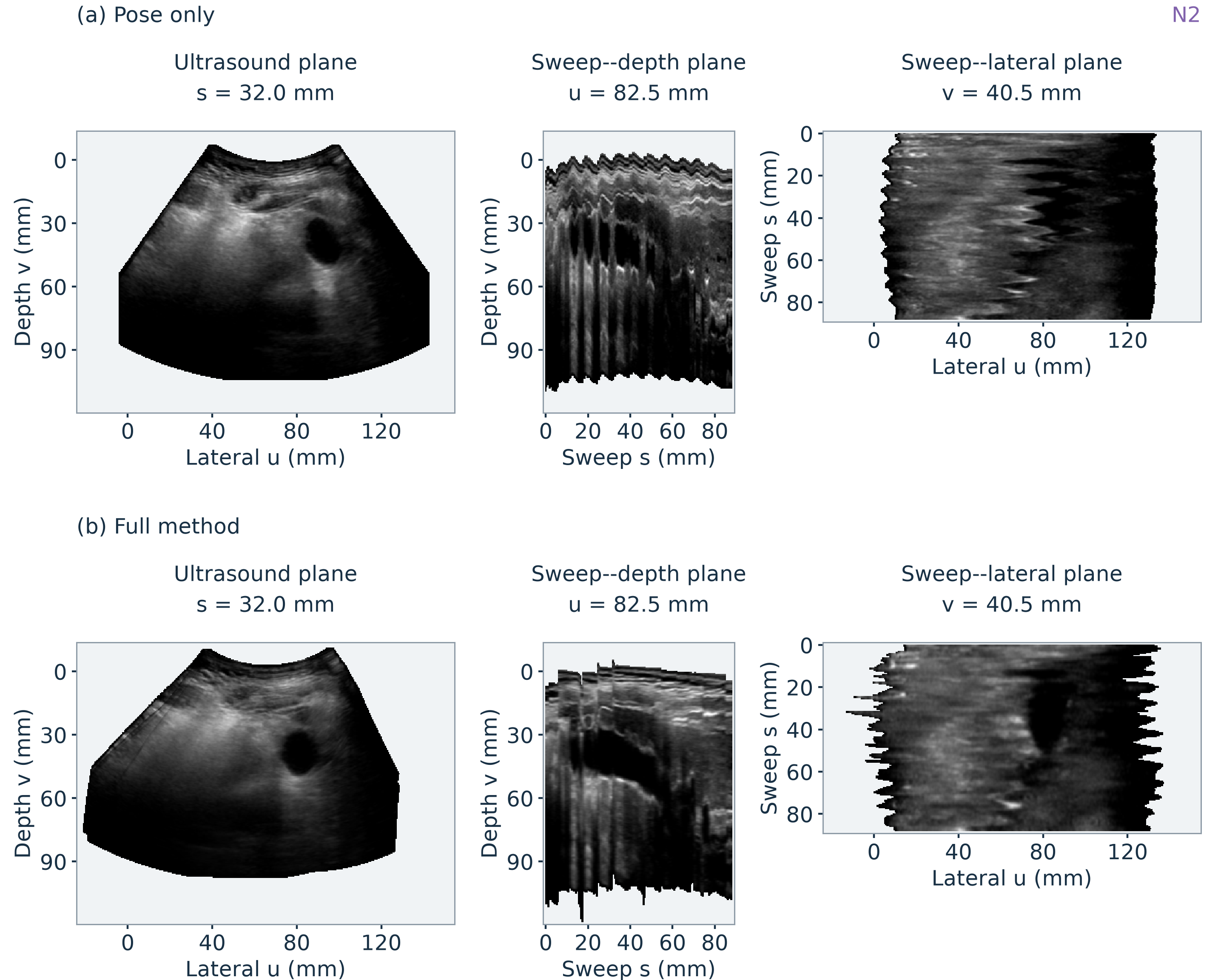}
    \caption{3D US reconstruction of N2 using (a) pose-only compounding and (b) the full framework, following the visualization settings in Fig.~\ref{fig:results_independent}.}
    \label{fig:results_independent_n2}
\end{figure*}

Figures~\ref{fig:results_independent} and~\ref{fig:results_independent_n2} compare the pose-only baseline with the full framework in three orthogonal planes for N1 and N2, respectively. Pose-only compounding exhibits pronounced periodic anatomical distortions along the sweep direction. The proposed framework reduces these boundary undulations, particularly in the sweep--depth and sweep--lateral planes, resulting in improved anatomical continuity. Minor local discontinuities remain visible, reflecting residual motion and reconstruction inconsistencies.

\subsection{Comparison with the Breath-Hold Reference}
\label{sec:results_cross_scan}
Table~\ref{tab:common_region_results} summarizes the comparison of N1 and N2 with the breath-hold reference H. Each pair is evaluated within its common acquired support, resulting in different retained portions of H. The proposed framework achieves Dice scores of 0.873 and 0.784, with corresponding ASDs of 1.139 and 1.491\,mm for N1--H and N2--H, respectively. The relative label volume differences are $-10.64\%$ and $+3.91\%$. These measurements characterize cross-scan anatomical agreement within the observed regions rather than absolute reconstruction accuracy.

\begin{table}[t]
    \caption{Comparison with the breath-hold reference.}
    \label{tab:common_region_results}
    \centering
    \footnotesize
    \setlength{\tabcolsep}{5pt}
    \begin{tabular}{lrr}
        \hline
        Measure & N1--H & N2--H \\
        \hline
        \textit{Grayscale} & & \\
        MAE & 0.115 & 0.126 \\
        RMSE & 0.156 & 0.167 \\
        RMAE (\%) & 53.16 & 61.61 \\
        NCC & 0.519 & 0.394 \\
        \hline
        \textit{Gallbladder} & & \\
        Dice & 0.873 & 0.784 \\
        ASD (mm) & 1.139 & 1.491 \\
        Normal-breathing volume (mL) & 9.040 & 6.352 \\
        Breath-hold volume (mL) & 10.116 & 6.113 \\
        $\Delta V$ (mL) & -1.076 & +0.239 \\
        $\Delta V$ (\%) & -10.64 & +3.91 \\
        \hline
    \end{tabular}
\end{table}

\begin{figure}[t]
    \centering
    \includegraphics[width=\columnwidth]{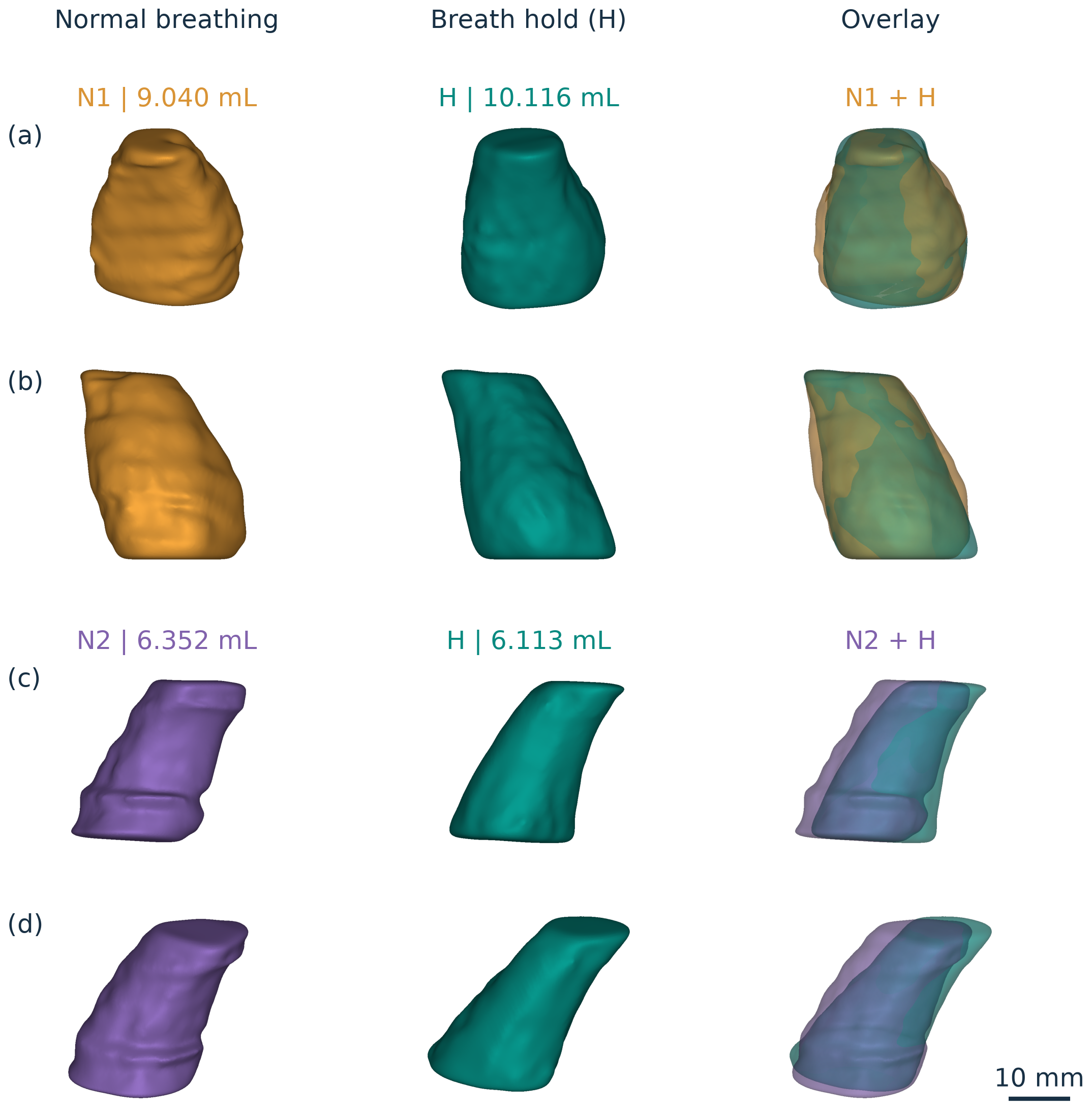}
    \caption{Gallbladder surface comparisons within common acquired regions: (a,b) N1--H and (c,d) N2--H. Orange, purple, and teal represent N1, N2, and H, respectively. All visualizations use a shared physical scale.}
    \label{fig:results_common_region}
\end{figure}

Figure~\ref{fig:results_common_region} illustrates the corresponding surface agreement between the normal-breathing reconstructions and H. Despite differences in acquisition trajectory and respiratory motion, both reconstructions exhibit similar overall curvature and local anatomical geometry to the corresponding breath-hold regions.

\begin{figure}[t]
    \centering
    \includegraphics[width=0.78\columnwidth]{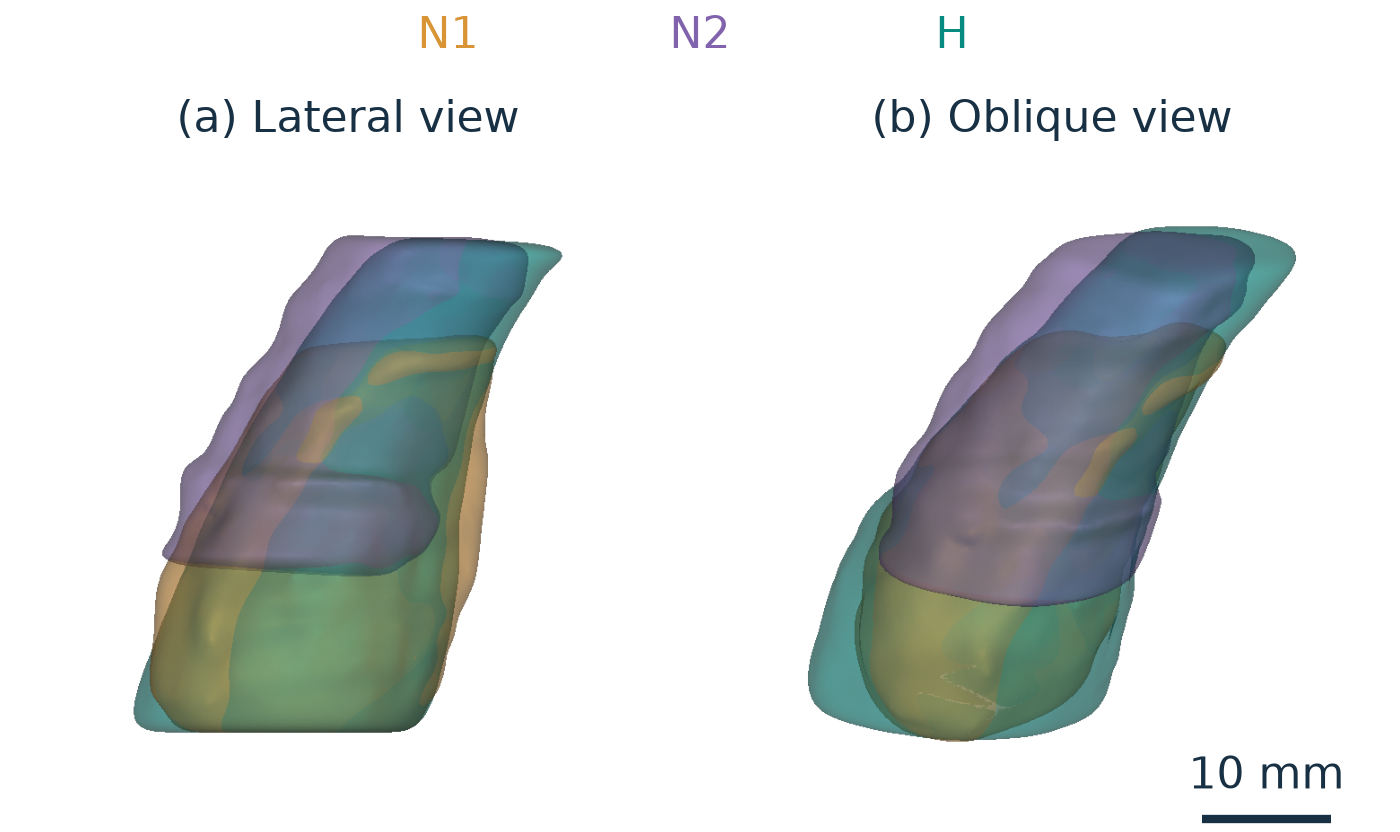}
    \caption{Joint visualization of the three independently reconstructed gallbladder surfaces in (a) lateral and (b) oblique views. Colors follow Fig.~\ref{fig:results_common_region}.}
    \label{fig:results_three_scans}
\end{figure}

Figure~\ref{fig:results_three_scans} further compares all three independently reconstructed surfaces. Although N1 and N2 cover partially different portions of the gallbladder, both broadly follow the corresponding geometry of H. Consistent contours are also observed within their central overlapping region, providing qualitative evidence of anatomical consistency across repeated free-breathing acquisitions.

\subsection{Ablation Study}
\label{sec:results_ablation}
\begin{figure*}[t]
    \centering
    \includegraphics[width=0.8\textwidth]{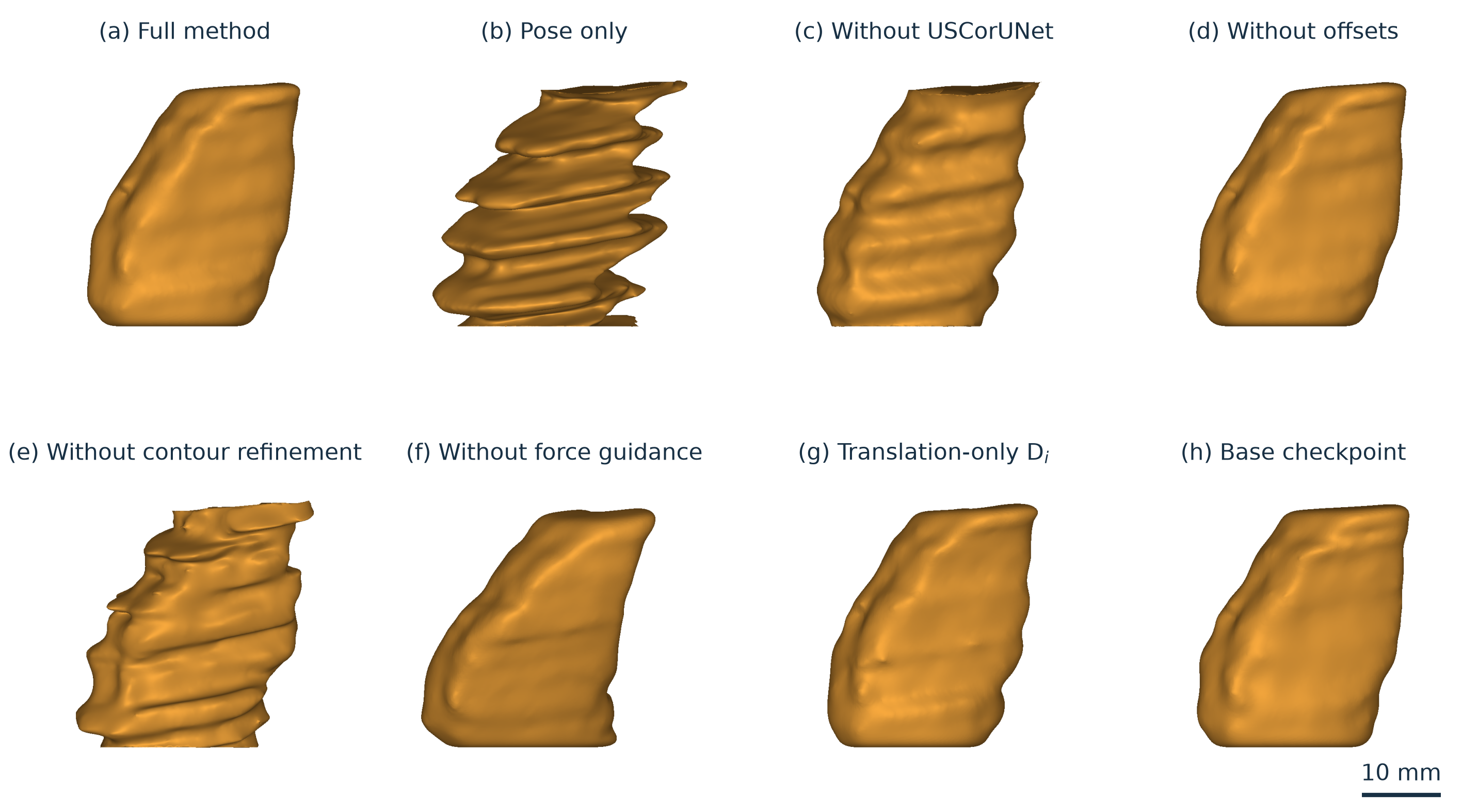}
    \caption{Gallbladder surface reconstructions of N1 under the eight ablation configurations. All panels use identical camera settings and physical scales. The configuration order follows Table~\ref{tab:ablation_results}.}
    \label{fig:results_ablation_n1}
\end{figure*}

Table~\ref{tab:ablation_results} summarizes the quantitative results of all eight configurations, while Fig.~\ref{fig:results_ablation_n1} illustrates their corresponding surface reconstructions for N1.

\begin{table*}[t]
    \caption{Quantitative evaluation of the ablation configurations. Bold values indicate the best performance for each scan pair.}
    \label{tab:ablation_results}
    \centering
    \begin{tabular}{l|rrrr|rr}
        \hline
        & \multicolumn{4}{c|}{Grayscale}
        & \multicolumn{2}{c}{Gallbladder} \\
        Configuration
        & MAE $\downarrow$
        & RMSE $\downarrow$
        & RMAE (\%) $\downarrow$
        & NCC $\uparrow$
        & Dice $\uparrow$
        & ASD (mm) $\downarrow$ \\
        \hline
        \textit{N1--H} \\
        Full & \textbf{0.1147} & \textbf{0.1559} & \textbf{53.16} & \textbf{0.519} & 0.873 & 1.139 \\
        Pose only & 0.1224 & 0.1634 & 56.76 & 0.442 & 0.709 & 2.176 \\
        w/o Dense Correction & 0.1232 & 0.1653 & 57.13 & 0.444 & 0.789 & 1.798 \\
        w/o Segment Alignment & 0.1159 & 0.1573 & 53.70 & 0.512 & 0.868 & 1.176 \\
        w/o Contour Refinement & 0.1152 & 0.1563 & 53.42 & 0.515 & 0.842 & 1.222 \\
        w/o Force Guidance & 0.1365 & 0.1774 & 63.27 & 0.351 & 0.591 & 3.452 \\
        Translation-only & 0.1153 & 0.1562 & 53.43 & 0.513 & 0.873 & 1.124 \\
        Base Checkpoint & 0.1170 & 0.1595 & 54.22 & 0.495 & \textbf{0.875} & \textbf{1.116} \\
        \hline
        \textit{N2--H} \\
        Full & 0.1260 & 0.1672 & 61.54 & 0.394 & \textbf{0.784} & \textbf{1.491} \\
        Pose only & 0.1280 & 0.1675 & 62.52 & 0.371 & 0.468 & 3.336 \\
        w/o Dense Correction & 0.1290 & 0.1685 & 63.02 & 0.367 & 0.493 & 3.717 \\
        w/o Segment Alignment & 0.1260 & 0.1670 & 61.53 & \textbf{0.395} & 0.765 & 1.633 \\
        w/o Contour Refinement & 0.1255 & 0.1669 & 61.32 & 0.394 & 0.727 & 1.834 \\
        w/o Force Guidance & 0.1334 & 0.1732 & 65.18 & 0.342 & 0.372 & 4.657 \\
        Translation-only & 0.1260 & 0.1661 & 61.56 & 0.390 & 0.708 & 1.952 \\
        Base Checkpoint & \textbf{0.1243} & \textbf{0.1646} & \textbf{60.73} & 0.391 & 0.752 & 1.714 \\
        \hline
    \end{tabular}
\end{table*}

\textbf{Overall framework:} Compared with pose-only compounding, the full framework improves the mean Dice score across the two scan pairs from 0.589 to 0.829 and reduces the mean ASD from 2.756 to 1.315\,mm, corresponding to a 52.3\% reduction. The improvement is also reflected in grayscale agreement and reduced transverse surface ridges (Fig.~\ref{fig:results_ablation_n1}(a,b)).

\textbf{Force-guided reference selection:} Removing force guidance leads to the largest deterioration in anatomical agreement among the evaluated ablations. Dice decreases to 0.591 and 0.372 for N1--H and N2--H, respectively, while ASD increases to 3.452 and 4.657\,mm. The resulting local shifts and surface distortions in Fig.~\ref{fig:results_ablation_n1}(f) highlight the importance of respiratory-informed reference selection for subsequent motion correction.

\textbf{Local dense motion correction:} Without dense motion correction, residual transverse ridges remain visible (Fig.~\ref{fig:results_ablation_n1}(c)), and Dice decreases to 0.789 and 0.493 for N1--H and N2--H, respectively. Translation-only correction achieves comparable anatomical agreement to the full method for N1 but performs less favorably for N2, where Dice decreases from 0.784 to 0.708 and ASD increases from 1.491 to 1.952\,mm. These findings suggest that spatially varying deformation correction provides additional benefits when a single translation is insufficient to represent local anatomical motion.

\textbf{Inter-segment alignment:} Removing segment offsets results in a relatively small reduction in anatomical agreement. Dice decreases to 0.868 and 0.765 for N1--H and N2--H, respectively, suggesting that segment-level alignment provides complementary correction of residual inconsistencies between neighboring reference segments.

\textbf{Global anatomical refinement:} Without contour refinement, residual transverse ridges become more pronounced, as shown in Fig.~\ref{fig:results_ablation_n1}(e). Dice decreases to 0.842 and 0.727, while ASD increases to 1.222 and 1.834\,mm for N1--H and N2--H, respectively. These results support the complementary role of global contour refinement in improving anatomical continuity after local motion correction.

\textbf{Network adaptation:} Compared with the released Base checkpoint, the adapted USCorUNet improves the Dice score from 0.752 to 0.784 and reduces ASD from 1.714 to 1.491\,mm for N2--H. Comparable performance is observed for N1--H, where the Base checkpoint achieves marginally better anatomical agreement. Thus, respiratory-specific adaptation provides benefits in one acquisition while maintaining comparable performance in the other.

Overall, the ablation results support the complementary contributions of force-guided reference selection, local motion correction, and global anatomical refinement. Their integration improves anatomical consistency and cross-scan agreement in both normal-breathing acquisitions.

\section{Discussion}
\label{sec:discussion}

The experimental results demonstrate the feasibility of integrating compliant robotic acquisition and anatomical motion compensation for 3D US reconstruction under respiratory motion. The reduced anatomical agreement observed without force guidance highlights the importance of respiratory-informed reference selection for reliable deformation correction. Meanwhile, local deformation correction and global contour refinement play complementary roles in improving anatomical consistency. These findings suggest that robotic acquisition and anatomical motion compensation should be considered jointly rather than as independent processes.

The current framework primarily addresses in-plane anatomical motion. The relatively slow scanning velocity of $2\,\mathrm{mm/s}$ reduces inter-frame displacement along the sweep direction, facilitating anatomical correspondence between neighboring US images. Under limited out-of-plane motion, local deformation correction and global anatomical refinement can partially mitigate residual reconstruction inconsistencies. The contour-guided refinement introduces a global anatomical prior while retaining contributions from the observed contours, aiming to improve reconstruction consistency without fully imposing a predefined organ shape. Further investigation of volumetric motion estimation and adaptive anatomical constraints could extend the framework to more complex motion patterns while improving geometric fidelity.

Robot-estimated interaction forces provide an indirect surrogate for respiratory motion without requiring additional sensing devices. Although these measurements are influenced by probe--tissue interaction, local tissue properties, and controller dynamics, the experimental results suggest their potential for guiding motion compensation. Future work may integrate force measurements, robot displacement, and US-derived motion information for more reliable respiratory characterization.

In the current experiments, the volunteer breathed spontaneously without a prescribed respiratory frequency, while deep breathing was avoided to maintain gallbladder visibility throughout the sweep. Extending the framework to larger respiratory excursions remains an important direction. Beyond adapting to respiratory motion, integration with intelligent physician--robot--patient interaction frameworks~\cite{song2025intelligent} may further facilitate patient cooperation through context-aware respiratory guidance and feedback during robotic US examinations.

This study represents an initial in vivo investigation of motion-compensated robotic US reconstruction in a healthy volunteer, with independent force measurements performed under static contact conditions. The breath-hold reconstruction provides a comparative anatomical reference for evaluating reconstruction consistency rather than absolute anatomical accuracy. Further validation across multiple subjects, abdominal organs, and respiratory conditions will be pursued to establish the broader applicability of the proposed framework.

\section{Conclusion}
\label{sec:conclusion}
We presented a respiratory motion-aware robotic ultrasound framework integrating compliant acquisition, force-guided motion correction, and global anatomical refinement for 3D US imaging. In vivo gallbladder experiments showed improved agreement with a breath-hold reference, increasing the mean Dice score from 0.589 to 0.829 and reducing the mean ASD by 52.3\% compared with pose-only compounding. These preliminary results demonstrate the feasibility of jointly addressing robot--tissue interaction and anatomical motion for volumetric US imaging. Future work will focus on out-of-plane motion compensation and broader in vivo validation.

\bibliographystyle{IEEEtran}
\bibliography{references}

\newpage

 




\vfill

\end{document}